\documentclass[10pt,twocolumn]{article}
\usepackage[letterpaper,textwidth=7in,textheight=9in,top=1in,columnsep=0.25in,hcentering]{geometry}
\usepackage[T1]{fontenc}
\usepackage{times}
\usepackage{amsmath,amssymb,amsthm}
\usepackage{booktabs,multirow,array,adjustbox}
\usepackage{graphicx}
\usepackage{xcolor}
\usepackage{url}
\usepackage[hidelinks]{hyperref}
\usepackage[numbers,sort&compress]{natbib}
\usepackage{caption}
\usepackage{tikz}
\usetikzlibrary{positioning,fit,backgrounds,arrows.meta,calc,decorations.pathreplacing}
\makeatletter
\renewcommand\section{\@startsection{section}{1}{\z@}{-2.0ex plus -0.5ex minus -0.2ex}{1.5ex plus 0.3ex minus 0.2ex}{\large\bfseries\raggedright}}
\renewcommand\subsection{\@startsection{subsection}{2}{\z@}{-1.8ex plus -0.5ex minus -0.2ex}{0.8ex plus 0.2ex}{\normalsize\bfseries\raggedright}}
\renewcommand\paragraph{\@startsection{paragraph}{4}{\z@}{1.5ex plus 0.5ex minus 0.2ex}{-1em}{\normalsize\bfseries}}
\makeatother

\newcommand{\R}{\mathbb{R}}
\newcommand{\NLL}{\mathrm{NLL}}
\newcommand{\ret}{\mathcal{R}}
\newcommand{\vis}{\mathcal{V}}

\begin{document}

\twocolumn[{
\begin{center}
\rule{\textwidth}{4pt}\\[0.2in]
{\fontsize{16}{19.5}\selectfont\bfseries Locating Visual Information in Hybrid Linear-Attention\\[1pt]
Vision-Language Models: Training-Free Interventions on the\\[1pt]
KV Cache, Recurrent State and Convolution Cache\par}
\vspace{0.18in}\rule{\textwidth}{1pt}\\[0.2in]
\textbf{Minseok Shin}\\
Horcrux Technologies, Seoul, Republic of Korea\\
\texttt{horcruxtech.ai@gmail.com}\quad\texttt{stevenshin16@korea.ac.kr}
\end{center}
\vspace{0.1in}
\begin{center}{\large\bfseries Abstract}\end{center}
\vspace{-0.5ex}
\begin{list}{}{\leftmargin=0.5in\rightmargin=0.5in}\item[]
Hybrid vision-language models that interleave linear-attention layers with softmax attention read an image into
two memories: the key-value (KV) rows of the visual tokens in the attention layers, and a fixed-size recurrent state
in the linear-attention layers. Visual-token pruning and multimodal KV-cache compression assume the image lives in
the first. We ask where it actually lives. On Qwen3.5-0.8B (a Gated DeltaNet hybrid with early fusion) we alter one
memory once, right after the last image token, and let the question and answer read the altered memory. A
dataset-level ratio of task accuracy, anchored at a no-image run and an unaltered run, measures how much of the
image's contribution each memory retains, with paired bootstrap intervals, on DocVQA, ChartQA, TextVQA and POPE.
Removing the visual KV rows leaves at most 7\% of the image's gain on the three reading tasks and 53\% on POPE;
removing the recurrent state leaves 66--97\% while the convolution cache still passes on the last visual tokens,
and 33--69\% once it is cleared too. Both memories are robust to precision after reading: 4-bit KV with a 6-bit
state keeps 96--101\% of the gain at a 4.6--5.0$\times$ smaller simulated cache, and error feedback adds nothing
measurable. At equal cost per visual token, 4-bit KV for every token keeps 98--100\%, while keeping a quarter of the
tokens at 16 bits keeps 31--48\% on reading tasks. Clearing all three carriers returns the model to its no-image
accuracy. The state also shapes the form of the answer: zeroing it changes the letter case of POPE answers, which
flips the sign of a loss-based ratio while accuracy barely changes. A 100-sample check on Qwen3.5-4B agrees: without
the visual KV rows at most 6\% of the gain is left on reading tasks, and zeroing the state (convolution cache kept)
loses none of it.
\end{list}
\vspace{0.25in}
}]

\section{Introduction}

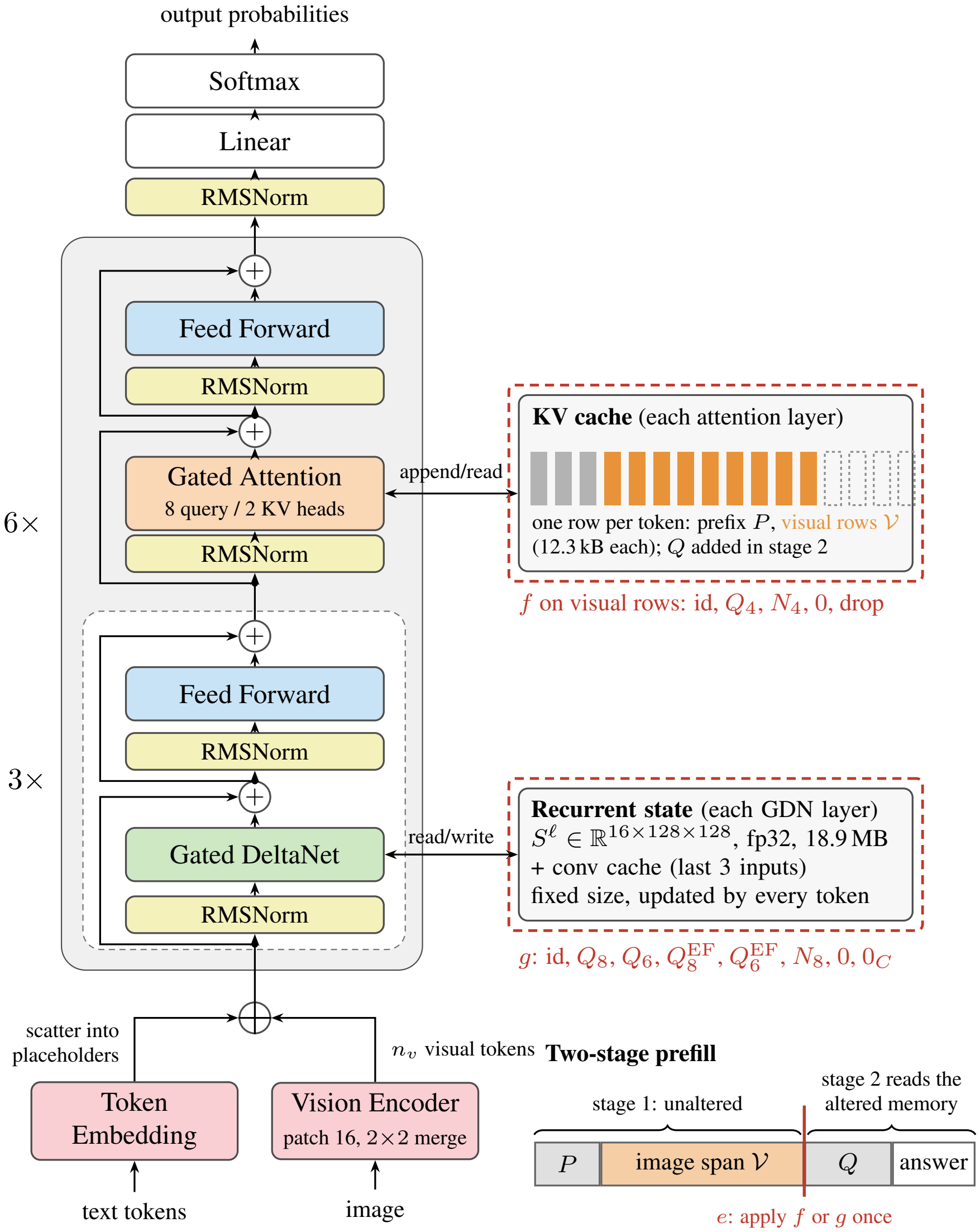
\begin{figure*}[tbp]
\centering
\resizebox{0.66\textwidth}{!}{\begin{tikzpicture}[
  font=\small, >={Stealth[length=4pt]}, line width=0.6pt,
  blk/.style={draw=black!70, rounded corners=3pt, minimum width=3.0cm, minimum height=0.62cm, align=center},
  nrm/.style={blk, fill=normc, minimum height=0.40cm, font=\footnotesize},
  gdn/.style={blk, fill=gdnc},
  att/.style={blk, fill=attc},
  ffn/.style={blk, fill=ffnc},
  emb/.style={blk, fill=embc, minimum width=2.4cm},
  add/.style={circle, draw=black!70, fill=white, inner sep=0pt, minimum size=0.36cm, font=\footnotesize},
  mem/.style={draw=black!70, rounded corners=3pt, fill=memc, align=left, font=\footnotesize, inner sep=4pt},
  cut/.style={draw=cutc, line width=0.9pt, dash pattern=on 3pt off 2pt, rounded corners=2pt},
  seg/.style={draw=black!60, minimum height=0.5cm, inner sep=0pt, font=\footnotesize, anchor=west},
]
\definecolor{normc}{HTML}{F4F1BB}
\definecolor{gdnc}{HTML}{CDE8C3}
\definecolor{attc}{HTML}{FAD7B5}
\definecolor{ffnc}{HTML}{C8E3F5}
\definecolor{embc}{HTML}{F9CFD3}
\definecolor{memc}{HTML}{F7F7F7}
\definecolor{viscol}{HTML}{E8933A}
\definecolor{cutc}{HTML}{C0392B}

\node[emb] (temb) at (-1.4,-1.55) {Token\\Embedding};
\node[emb] (venc) at ( 1.4,-1.55) {Vision Encoder\\{\scriptsize patch 16, $2{\times}2$ merge}};
\node[font=\footnotesize] (tin) at (-1.4,-2.6) {text tokens};
\node[font=\footnotesize] (iin) at ( 1.4,-2.6) {image};
\draw[->] (tin) -- (temb);
\draw[->] (iin) -- (venc);
\node[add] (fuse) at (0,-0.35) {};
\draw (fuse.north) -- (fuse.south) (fuse.west) -- (fuse.east);
\draw[->] (temb.north) |- (fuse.west);
\draw[->] (venc.north) |- (fuse.east);
\node[font=\scriptsize, anchor=west] at ($(venc.north)!0.5!(venc.north|-fuse)+(0.06,0)$) {$n_v$ visual tokens};
\node[font=\scriptsize, anchor=south east, align=right] at ($(temb.north)+(-0.05,0.05)$) {scatter into\\placeholders};

\node[nrm] (n1) at (0,0.85) {RMSNorm};
\node[gdn] (gdn) at (0,1.55) {Gated DeltaNet};
\node[add] (a1) at (0,2.22) {$+$};
\node[nrm] (n2) at (0,2.75) {RMSNorm};
\node[ffn] (f1) at (0,3.42) {Feed Forward};
\node[add] (a2) at (0,4.09) {$+$};
\node[nrm] (n3) at (0,5.05) {RMSNorm};
\node[att] (att) at (0,5.75) {Gated Attention\\[-1pt]{\scriptsize 8 query / 2 KV heads}};
\node[add] (a3) at (0,6.47) {$+$};
\node[nrm] (n4) at (0,7.00) {RMSNorm};
\node[ffn] (f2) at (0,7.67) {Feed Forward};
\node[add] (a4) at (0,8.34) {$+$};
\node[nrm] (nf) at (0,9.20) {RMSNorm};
\node[blk, fill=white] (lin) at (0,9.85) {Linear};
\node[blk, fill=white] (sm) at (0,10.55) {Softmax};
\node[font=\footnotesize] (outp) at (0,11.3) {output probabilities};

\draw[->] (fuse.north) -- (n1.south);
\foreach \a/\b in {n1/gdn, gdn/a1, a1/n2, n2/f1, f1/a2, a2/n3, n3/att, att/a3, a3/n4, n4/f2, f2/a4, a4/nf, nf/lin, lin/sm, sm/outp}
  \draw[->] (\a.north) -- (\b.south);

\foreach \n/\a in {n1/a1, n2/a2, n3/a3, n4/a4} {
  \draw[->] ($(\n.south)+(0,-0.12)$) -- ++(-1.8,0) |- (\a.west);
  \fill ($(\n.south)+(0,-0.12)$) circle (1.1pt);
}

\coordinate (r3l) at ($(n1.south)+(-2.0,-0.18)$);
\coordinate (r3r) at ($(a2.north)+(1.75,0.1)$);
\coordinate (r8l) at ($(n1.south)+(-2.25,-0.42)$);
\coordinate (r8r) at ($(a4.north)+(1.95,0.2)$);
\begin{scope}[on background layer]
  \draw[black!70, fill=black!6, rounded corners=8pt] (r8l) rectangle (r8r);
  \draw[black!55, fill=white, rounded corners=6pt, dash pattern=on 2pt off 1.5pt] (r3l) rectangle (r3r);
\end{scope}
\node[anchor=east, font=\normalsize] at ($(r3l)!0.5!(r3l|-r3r)+(-0.3,0)$) {$3\times$};
\node[anchor=east, font=\normalsize] at ($(r8l|-n3)+(-0.1,0.35)$) {$6\times$};

\node[mem, anchor=west, text width=4.3cm] (state) at ($(gdn.east)+(1.55,0)$)
  {\textbf{Recurrent state} (each GDN layer)\\
   $S^{\ell}\in\mathbb{R}^{16\times128\times128}$, fp32, 18.9\,MB\\
   + conv cache (last 3 inputs)\\
   fixed size, updated by every token};
\draw[<->] (gdn.east) -- (state.west) node[midway, above, font=\scriptsize] {read/write};
\node[cut, fit=(state), inner sep=3pt] (gcut) {};
\node[anchor=north west, text=cutc, font=\footnotesize] at (gcut.south west)
  {$g$: id, $Q_8$, $Q_6$, $Q^{\mathrm{EF}}_{8}$, $Q^{\mathrm{EF}}_{6}$, $N_8$, $0$, $0_C$};

\node[mem, anchor=west, text width=4.3cm, minimum height=2.05cm] (kv) at ($(att.east)+(1.55,0.12)$) {};
\node[anchor=north west, font=\footnotesize] at ($(kv.north west)+(0.04,-0.03)$) {\textbf{KV cache} (each attention layer)};
\foreach \i in {0,...,15} {
  \pgfmathsetmacro{\xx}{0.15+\i*0.285}
  \ifnum\i<3
    \fill[black!30] ($(kv.south west)+(\xx,0.78)$) rectangle ++(0.19,0.62);
  \else\ifnum\i<12
    \fill[viscol] ($(kv.south west)+(\xx,0.78)$) rectangle ++(0.19,0.62);
  \else
    \draw[black!45, dash pattern=on 1pt off 1pt] ($(kv.south west)+(\xx,0.78)$) rectangle ++(0.19,0.62);
  \fi\fi
}
\node[anchor=south west, font=\scriptsize, align=left] at ($(kv.south west)+(0.04,0.04)$)
  {one row per token: prefix $P$, \textcolor{viscol}{visual rows $\mathcal{V}$}\\(12.3\,kB each); $Q$ added in stage 2};
\draw[<->] (att.east) -- (att.east -| kv.west) node[midway, above, font=\scriptsize] {append/read};
\node[cut, fit=(kv), inner sep=3pt] (fcut) {};
\node[anchor=north west, text=cutc, font=\footnotesize] at (fcut.south west)
  {$f$ on visual rows: id, $Q_4$, $N_4$, $0$, drop};

\coordinate (tl) at (3.25,-2.05);
\node[seg, fill=black!12, minimum width=0.75cm] (sP) at (tl) {$P$};
\node[seg, fill=viscol!45, minimum width=2.35cm] (sV) at (sP.east) {image span $\mathcal{V}$};
\node[seg, fill=black!12, minimum width=1.0cm] (sQ) at (sV.east) {$Q$};
\node[seg, fill=white, minimum width=0.95cm] (sA) at (sQ.east) {answer};
\draw[cutc, line width=1pt] ($(sV.north east)+(0,0.42)$) -- ($(sV.south east)+(0,-0.12)$)
  node[below, font=\scriptsize] {$e$: apply $f$ or $g$ once};
\draw[decorate, decoration={brace, amplitude=3pt}] ($(sP.north west)+(0,0.08)$) -- ($(sV.north east)+(-0.04,0.08)$)
  node[midway, above=3pt, font=\scriptsize] {stage 1: unaltered};
\draw[decorate, decoration={brace, amplitude=3pt}] ($(sQ.north west)+(0.04,0.08)$) -- ($(sA.north east)+(0,0.08)$)
  node[midway, above=3pt, font=\scriptsize, align=center] {stage 2 reads the\\altered memory};
\node[anchor=south west, font=\footnotesize\bfseries] at ($(sP.north west)+(0,0.75)$) {Two-stage prefill};
\end{tikzpicture}}
\caption{Qwen3.5 as a hybrid VLM and the two memories it keeps. Left: the decoder stack (pre-norm layers, six
groups of three Gated DeltaNet layers and one gated attention layer for 0.8B; eight for 4B and 9B); visual tokens from the vision
encoder replace placeholder tokens at the input embedding (early fusion). Right: the recurrent state of each GDN
layer (fixed size, updated by every token) and the KV cache of each attention layer (one row per token, visual rows
in orange). The prompt is read in two stages; right after the last image token ($e$) one memory is altered once,
by $f$ on the visual KV rows or by $g$ on the state (red), and the question and the answer then read the altered
memory.}
\label{fig:overview}
\end{figure*}

A transformer vision-language model (VLM) keeps everything it has read about an image in one place: the keys and
values of the visual tokens, one row per token and layer. Visual-token pruning
\citep{chen2024fastv,zhang2025sparsevlm,shang2025prumerge,yang2025visionzip,xing2025pyramiddrop} and multimodal
KV-cache compression \citep{wan2024lookm,tu2025vlcache} are built on that picture: removing or compressing a visual
token's row removes or compresses what the model knows about that part of the image.

Hybrid models break the picture. Qwen3.5 \citep{qwen2026qwen35} repeats three Gated DeltaNet (GDN) layers
\citep{yang2025gdn} and one gated softmax-attention layer, and it is natively multimodal: visual features enter
at the input embedding and pass through the same stack as text (early fusion; Section~\ref{sec:arch}). When the
last image token has been processed, the image has been written into two memories. The attention layers hold the
KV rows of the visual tokens, as in a transformer. The GDN layers hold a fixed-size recurrent state that has been
updated by every visual token and is not indexed by token at all. In our setting this state is larger than the
visual KV rows of any image we feed (Section~\ref{sec:sizes}).

Which of the two memories does the model consult when it answers a question about the image? The answer decides
what token pruning and KV compression can safely do to a hybrid VLM, and whether the recurrent state, which a
serving engine stores at full precision regardless of the KV format \citep{vllm2026fp8kv}, is a place where image
information can be lost. It is not obvious a priori. The state is written by every visual token but has a finite
capacity and forgets through a learned decay; the KV rows keep every token exactly but sit in only one layer in
four.

We answer the question with training-free interventions (Figure~\ref{fig:overview}). The prompt is read in two stages: the prefix and the
image first, then the question (Section~\ref{sec:twostage}). Between the stages we alter exactly one memory once:
we zero it, quantize it, or replace it by matched noise, or we remove visual tokens before they are read. The
question and the answer then read the altered memory. We measure the effect with the task accuracy of the greedy
answer, normalised between a run without the image and an unaltered run (Section~\ref{sec:metric}), so that $1$
means the altered memory still supplies everything the image contributed and $0$ means nothing is left; the same
ratio of the teacher-forced loss of the reference answer is reported alongside.

Two text-only studies of the same model family frame the question. Split-prefill experiments on Qwen3.5 and
Falcon-H1 keep only the KV cache or only the recurrent state of a prefilled context and find that exact retrieval
survives only through attention, while the output language and a persona survive through the recurrent state
\citep{afendulev2026recalls}. Quantizing both memories at every write found the recurrent state to be the fragile
one under long generation \citep{shin2026hybridquant}. Neither involves images. An image differs from a text
context in two ways that matter here: it is long (up to 1,280 tokens in our setting) and dense, and the questions
asked about it range from reading a single word (DocVQA, TextVQA) to judging whether an object is present at all
(POPE). The retrieval-versus-gist split of \citep{afendulev2026recalls} predicts that reading tasks depend on the
KV rows and presence judgements less so; our tasks test that prediction for visual content. For hybrid
Mamba--Transformer video models, token reduction has been found to behave like compression rather than dropping
because the state keeps information from discarded tokens \citep{jiang2026stateful}; we measure that state
contribution directly, for still images and Gated DeltaNet.

\paragraph{Contributions.}
\begin{itemize}\setlength\itemsep{1pt}
\item A one-shot intervention protocol for hybrid VLMs that separates the two memories at the end of the image
span, with a dataset-level retained ratio and paired bootstrap intervals (Sections~\ref{sec:twostage}--\ref{sec:metric}).
\item Reading tasks need the visual KV rows: without them the recurrent state supplies at most 7\% of the image's
gain in accuracy, against 53\% for object presence (Section~\ref{sec:res-probe}).
\item Three carriers, not two: the convolution cache of the GDN layers raises what is left after zeroing the state
from 33--69\% to 66--97\%, and removing KV rows, state and convolution cache together returns the model to its
no-image accuracy (Section~\ref{sec:res-probe}).
\item After reading, 4-bit KV and a 6-bit state are lossless within the bootstrap intervals, without error
feedback (Section~\ref{sec:res-bits}); at equal KV cost, quantizing every visual token beats keeping fewer tokens by
50--70 points of retained gain on reading tasks (Section~\ref{sec:res-tokens}).
\item A loss-based retained ratio can invert when an intervention changes the answer's form rather than its content;
we show this for letter case on POPE and report accuracy as the primary measure (Section~\ref{sec:res-scores}).
\item At 4B the split is sharper: removing the visual KV rows leaves 5--6\% on reading tasks, and zeroing the state
(convolution cache kept) leaves the full gain on every task (Section~\ref{sec:res-scale}).
\end{itemize}

\section{Related Work}

\paragraph{Visual-token reduction.}
FastV drops visual tokens after an early layer on the evidence of low attention to them \citep{chen2024fastv};
SparseVLM ranks visual tokens with text-guided attention \citep{zhang2025sparsevlm}; LLaVA-PruMerge and VisionZip
select and merge tokens at the vision encoder output \citep{shang2025prumerge,yang2025visionzip}; PyramidDrop
removes tokens progressively with depth \citep{xing2025pyramiddrop}; token merging goes back to ToMe
\citep{bolya2023tome}. All of these are designed and evaluated on transformer language backbones, where the
visual-token rows are the only memory of the image. For Mamba-based multimodal models, DTP scores visual tokens
from the selective-scan parameters instead of attention \citep{park2026dtp}; for hybrid video models, token
reduction is reported to act as compression because the state keeps what dropped tokens contributed
\citep{jiang2026stateful}.

\paragraph{Multimodal KV-cache compression.}
LOOK-M and VL-Cache compress the KV cache of multimodal inputs with modality-aware eviction and budget allocation
\citep{wan2024lookm,tu2025vlcache}. KV quantization for text, e.g.\ KIVI \citep{liu2024kivi} and KVQuant
\citep{hooper2024kvquant}, applies unchanged to the visual rows we quantize. CalibQuant quantizes the visual KV
cache of transformer VLMs down to 1 bit and argues that, unlike token dropping, quantization keeps every visual
token \citep{han2025calibquant}; we test that trade-off at matched cost in a hybrid model.

\paragraph{Where visual information flows.}
Attention-knockout and patching studies of transformer VLMs trace how image information reaches the answer.
In InternVL2-76B and LLaVA-1.5-7B, the query tokens come to store global image information, cross-modal flow is
concentrated in about a quarter of the layers in the middle of the network, and fine-grained details are read from
the image tokens directly \citep{kaduri2025whats}. In LLaVA models, general visual features move into the question
tokens in lower layers and question-relevant object information in middle layers before reaching the last position
\citep{zhang2025crossmodal}; removing object-specific visual tokens lowers object identification by more than 70\%
\citep{neo2025interpreting}. Causal patching separates a direct pathway, read from the image tokens, from a
text-mediated pathway through the query tokens, chosen per task, with the second acting as a fallback when the
first is ablated \citep{salazar2026pathways}. In a hybrid model the text-mediated route has a second carrier: the
recurrent state delivers image information to the question tokens without any attention to the image rows.
Zeroing the visual KV rows removes the direct pathway in the attention layers and leaves this route intact;
zeroing the state does the converse.

\paragraph{The two memories of hybrid models.}
Afendulev et al.\ separate the KV cache and the recurrent state of text contexts by keeping one and dropping the
other (the convolution cache is dropped with the state) and by swapping states between contexts
\citep{afendulev2026recalls}. We differ in the input (an image span inside the prompt, followed by the question),
in the interventions (graded: quantization, error feedback, matched noise and token deletion besides removal) and
in the measure (accuracy and loss ratios anchored at no-image and full runs). Hybrid video models have used the state as
evidence for which visual tokens to keep: as a carrier of discarded tokens \citep{jiang2026stateful} and, through
its change over a chunk, as a query-free eviction signal for the KV cache \citep{kwon2026deltas}.
Closest to our removal experiments, an appendix of Lei et al.\ \citep{lei2026justmlps} applies two
interventions to Qwen3.5-4B: the recurrent state of every Gated DeltaNet layer is reset to its
value before the image, and question tokens are blocked from attending to the visual keys and
values in selected attention layers. They report a limited effect of the first, and a large
drop when only two of the eight attention layers (indices 11 and 15) are blocked, against a
much smaller one for the other six. Our removal results agree in
direction. We add the convolution cache as a third carrier, a retained ratio with bootstrap
intervals, graded interventions (quantization, matched noise and token deletion at equal
cost), and reading tasks; our state removal zeroes the state and so also forgets the prefix
(Section~\ref{sec:caveats}), whereas theirs restores the pre-image state.

\paragraph{Linear and hybrid VLMs; recurrent-state compression.}
Mamba-based VLMs replace the language backbone by a state-space model \citep{zhao2025cobra,qiao2024vlmamba};
there the state is the only memory of the image. InfiniteVL interleaves a small fraction of full-attention layers
with Gated DeltaNet in a VLM built by distillation \citep{tao2025infinitevl}; Qwen3.5 is natively pretrained as a
hybrid on text and images \citep{qwen2026qwen35}. Post-training quantization of the recurrent state of GDN and
related layers has been studied for text \citep{zhang2026damp,yao2026stepquant,pan2026leapquant}, and jointly with
the KV cache in \citep{shin2026hybridquant}. None of these isolates the image.

\section{Background}

\subsection{Qwen3.5 as a hybrid VLM}\label{sec:arch}
Qwen3.5 has $L$ decoder layers in repeating groups of three GDN layers and one gated softmax-attention layer, so
$L_a = L/4$ attention and $L_g = 3L/4$ GDN layers. For the 0.8B model we study $L=24$, $L_a=6$, $L_g=18$;
the 4B and 9B models have $L=32$ (Table~\ref{tab:geometry}).

\paragraph{Early fusion.} A vision encoder with patch size $p=16$ and $m\times m$ spatial merging ($m=2$) turns an
image resized to $H\times W$ pixels (both multiples of $pm=32$) into
\begin{equation}
n_v = \frac{H}{p}\cdot\frac{W}{p}\cdot\frac{1}{m^2} = \frac{HW}{(pm)^2}
\label{eq:nv}
\end{equation}
visual tokens, which replace $n_v$ placeholder tokens in the input embedding. In the transformers implementation we
use, this scatter at the input embedding is the only place where visual features enter the language model; no
visual features are injected at intermediate layers (Appendix~\ref{app:premises}, premise 1). Visual tokens get
three-dimensional rotary positions (temporal, height, width; M-RoPE \citep{wang2024qwen2vl}) on the first quarter
of each attention head's dimensions. We cap the image at $HW \le 1{,}310{,}720$ pixels, so $n_v \le 1{,}280$.

\subsection{Gated DeltaNet}\label{sec:gdn}
Each GDN head keeps a matrix $S_t\in\R^{d_k\times d_v}$. With L2-normalised key $k_t\in\R^{d_k}$, query
$q_t\in\R^{d_k}$ (further scaled by $d_k^{-1/2}$), value $v_t\in\R^{d_v}$, decay $\alpha_t\in(0,1)$ and write
strength $\beta_t\in(0,1)$, computed per head from the input at $t$ as
$\alpha_t=\exp\!\big(-e^{A}\,\mathrm{softplus}(a_t+b)\big)$ and $\beta_t=\mathrm{sigmoid}(\beta'_t)$ with $a_t,\beta'_t$
linear in the input and $A,b$ learned, the state is first decayed and then corrected along $k_t$:
\begin{align}
S_t &= \alpha_t S_{t-1} + \beta_t\, k_t\big(v_t - \alpha_t S_{t-1}^{\top}k_t\big)^{\top} \nonumber\\
    &= \alpha_t\big(I-\beta_t k_t k_t^{\top}\big)S_{t-1} + \beta_t\, k_t v_t^{\top}, \label{eq:gdn}\\
o_t &= S_t^{\top} q_t. \label{eq:gdnout}
\end{align}
This is the order of operations of the reference recurrence in the implementation (decay, read
$(\alpha_tS_{t-1})^{\top}k_t$, write). Prefill computes the same recurrence in chunks, but the state is written to
the cache once per forward call, at its end (premise 5). Before the recurrence, $q,k,v$ pass through a causal
depthwise convolution of kernel size $\omega=4$ whose cache holds the last inputs; we return to it in
Section~\ref{sec:caveats}.

\subsection{Two memories and their sizes}\label{sec:sizes}
With $H_{kv}$ KV heads of dimension $d$ per attention layer and $H$ GDN value heads, a sequence of $T$ tokens
leaves
\begin{equation}
|\mathrm{KV}|(T) = 2L_aH_{kv}d\,T, \qquad |S| = L_gHd_kd_v
\label{eq:sizes}
\end{equation}
elements in the two memories (the factor 2 counts keys and values). The implementation stores the KV cache in the
model dtype (bf16, 16 bits) and the recurrent state in fp32 (32 bits; premise 3). For 0.8B,
$|\mathrm{KV}|(T)=6{,}144\,T$ and $|S|=18\cdot16\cdot128\cdot128=4{,}718{,}592$, i.e.\ 12.3\,kB of KV per token
and an 18.9\,MB state. The visual rows of an image therefore occupy $0.0123\,n_v$\,MB, at most 15.7\,MB at
$n_v=1{,}280$, and the two are equal only at
\begin{equation}
n_v^{\star} = \frac{32\,|S|}{16\cdot 2L_aH_{kv}d} = 1{,}536
\label{eq:crossover}
\end{equation}
visual tokens. The 4B and 9B models have both memories $8/3$ times larger (32.8\,kB per token, 50.3\,MB) and the
same crossover. Every image in this study leaves a state larger than its own KV rows. (The crossover of 768 tokens
in \citep{shin2026hybridquant} counts the state in bf16; the implementation used here keeps it in fp32.)

\begin{table}[t]
\centering\small
\caption{Cache geometry, from the model configurations. Sizes by \eqref{eq:sizes}; KV in bf16, state in fp32.}
\label{tab:geometry}
\setlength{\tabcolsep}{3.2pt}
\begin{adjustbox}{max width=\columnwidth}
\begin{tabular}{lcccccccc}
\toprule
Model & $L$ & $L_a$ & $L_g$ & $H_{kv}$ & $d$ & $H$ & $d_k{=}d_v$ & $|S|$ (MB) \\
\midrule
Qwen3.5-0.8B & 24 & 6 & 18 & 2 & 256 & 16 & 128 & 18.9 \\
Qwen3.5-4B & 32 & 8 & 24 & 4 & 256 & 32 & 128 & 50.3 \\
Qwen3.5-9B & 32 & 8 & 24 & 4 & 256 & 32 & 128 & 50.3 \\
\bottomrule
\end{tabular}
\end{adjustbox}\\[2pt]
\footnotesize GDN key heads: 16 in all three; the state is per value head. Query heads: 8 (0.8B), 16 (4B, 9B).
Vision encoder: patch 16, merge 2; depth 12 (0.8B), 24 (4B), 27 (9B). 0.8B is run in full and 4B as a check
(Section~\ref{sec:res-scale}); 9B is not run in this version.
\end{table}

\section{Method}

\subsection{Two-stage prefill and the intervention point}\label{sec:twostage}
A prompt is the token sequence $x = (P,\vis,Q)$: a prefix $P$ (chat template up to and including the
vision-start token), the image span $\vis=\{s,\dots,e-1\}$ of $n_v=e-s$ placeholder positions carrying the visual
features, and the question $Q$ (vision-end token, question, instruction and the assistant header). Let
$\mathcal{M}_e$ be the state of all caches after the first $e$ tokens:
\begin{equation}
\mathcal{M}_e = \big(\{K^{\ell}_{1:e},V^{\ell}_{1:e}\}_{\ell\in\mathcal{A}},\ \{S^{\ell}_e,\,C^{\ell}_e\}_{\ell\in\mathcal{G}}\big),
\end{equation}
with $\mathcal{A}$, $\mathcal{G}$ the attention and GDN layers and $C^{\ell}_e$ the convolution cache. Stage~1 runs
$(P,\vis)$ with unaltered computation. An intervention $\phi$ maps $\mathcal{M}_e$ to $\phi(\mathcal{M}_e)$. Stage~2
runs $Q$ on $\phi(\mathcal{M}_e)$ without further alteration; the reference answer is then scored by teacher forcing
on a copy of the resulting cache, and a greedy answer of at most 16 tokens is decoded on the original. Because
nothing is altered after the image, any effect of $\phi$ is an effect on what the image left behind. All
conditions, including the unaltered one, use the same two-stage path. On the first 50 samples of each
task, the unaltered two-stage run and the stock single-pass forward give mean gold losses that differ by at most
0.007 nats per token (0.21\% of the blind--full gap; per-sample differences up to 0.32 from bf16 rounding of the
split), so the split itself does not move the anchors.

\subsection{Interventions}\label{sec:interventions}
\paragraph{KV side.} For every attention layer, the rows of the visual positions are replaced,
$K^{\ell}_{\vis}\leftarrow f(K^{\ell}_{\vis})$ and $V^{\ell}_{\vis}\leftarrow f(V^{\ell}_{\vis})$, with
$f\in\{\mathrm{id},\,Q_4,\,N_4,\,0\}$, or the visual rows are removed from the cache altogether (\emph{drop}). Rows
of $P$ are not touched, and rows of $Q$ are written later by stage~2. After a drop, the causal-mask positions of later
tokens follow the shorter cache while their rotary positions are unchanged, so the result equals keeping the rows and
masking their attention columns (verified to $10^{-4}$ on a test model).
Keys are cached after the rotary embedding, so $f$ acts on rotated keys.

\paragraph{State side.} For every GDN layer, $S^{\ell}_e\leftarrow g(S^{\ell}_e)$ with
$g\in\{\mathrm{id},\,Q_8,\,Q_6,\,Q_8^{\mathrm{EF}},\,Q_6^{\mathrm{EF}},\,N_8,\,0\}$; these leave the convolution
cache $C^{\ell}_e$ in place. A last level, $0_C$, zeroes both $S^{\ell}_e$ and $C^{\ell}_e$, so that nothing of the
image survives in the GDN layers.

\paragraph{Quantizer.} $Q_b$ is asymmetric uniform round-to-nearest with one scale and zero point per group of
$G=128$ consecutive elements along the last dimension (the head dimension $d=256$ for keys and values, two groups
per head and token; $d_v$ for the state, one group per row $S[h,i,:]$). For a group $x\in\R^{G}$,
\begin{equation}
\begin{gathered}
\sigma = \frac{\max x-\min x}{2^b-1},\qquad z = \big\lfloor -\min x/\sigma \big\rceil,\\
Q_b(x) = \sigma\Big(\mathrm{clamp}\big(\lfloor x/\sigma\rceil + z,\,0,\,2^b-1\big) - z\Big),
\end{gathered}
\label{eq:quant}
\end{equation}
where $\lfloor\cdot\rceil$ rounds to the nearest integer and $\sigma$ is floored at $10^{-8}$. Quantization is
simulated in fp32 and cast back to the cache dtype. Because the grid spans the group's range, every element is
within half a step of its stored value, $|Q_b(x)_i-x_i|\le\sigma/2$, i.e.\ at most $1/(2(2^b-1))$ of the group
range: 3.3\% at 4 bits, 0.79\% at 6 bits and 0.20\% at 8 bits.

\paragraph{Matched noise.} $N_b$ adds Gaussian noise with the energy of $b$-bit quantization error but none of its
structure. For a cache tensor $X$ (one layer's visual keys, values, or state),
\begin{equation}
\begin{aligned}
N_b(X) &= X + \rho_b(X)\,Z,\\
\rho_b(X) &= \sqrt{\tfrac{1}{|X|}\textstyle\sum\big(Q_b(X)-X\big)^2},
\end{aligned}
\label{eq:noise}
\end{equation}
with $Z$ standard normal entries of the shape of $X$. The generator is re-seeded (seed 0) for every tensor, so
tensors of the same shape receive the same $Z$, across layers and samples, scaled by their own $\rho_b$. The RMS
$\rho_b$ is taken over the whole tensor, so noise is spread uniformly where quantization error is concentrated
in high-range groups.

\paragraph{Error feedback during the image.} Quantizing the state once after the image ($Q_b$ above) commits one
rounding error. With error feedback the image is read in chunks of at most 256 visual tokens, with boundaries
$s=e_0<e_1<\dots<e_C=e$, $C=\lceil n_v/256\rceil\le 5$. Let $\hat S_{e_u}$ be the state after running chunk $u$
from the stored state $\tilde S_{e_{u-1}}$, with $\tilde S_{e_0}=S_s$ the unaltered state after the prefix. Then
\begin{equation}
\tilde S_{e_u} = Q_b\big(\hat S_{e_u} + r_{u-1}\big),\quad r_u = \hat S_{e_u} + r_{u-1} - \tilde S_{e_u},
\label{eq:ef}
\end{equation}
with $r_0=0$; the final residual $r_C$ is discarded and $\tilde S_{e}$ is what the question reads. Each chunk is a
separate forward call, because the state is written once per call (premise 5). For $n_v\le 256$, $C=1$ and
$Q_b^{\mathrm{EF}}=Q_b$. Error feedback here therefore acts across at most five stores, unlike decoding in
\citep{shin2026hybridquant}, where it acts across every generated token.

\paragraph{Zeroing and removal.} $f=0$ sets visual keys and values to zero and $f=$ drop removes them; $g=0$ sets
every GDN state to zero and $g=0_C$ also its convolution cache. Section~\ref{sec:caveats} states what each removes and
what it leaves; the pairs (0, drop) and ($0$, $0_C$) separate the two side effects from the removal itself.

\paragraph{Visual-token deletion.} A keep set $I\subset\{0,\dots,n_v-1\}$ of size $n_v'=\max(1,\mathrm{round}(\kappa
n_v))$, $\kappa\in\{0.5,0.25\}$, is chosen uniformly, $I=\{\lfloor j\,n_v/n_v'\rfloor : j=0,\dots,n_v'-1\}$, or at random
without replacement (seed 0). The other visual tokens are removed from the input before the language model, so
neither memory ever sees them; the kept tokens keep their original M-RoPE positions, and the vision encoder still
sees the full image. Deletion shrinks the visual KV rows to $n_v'$ and leaves $|S|$ unchanged.

\paragraph{Every-write quantization.} For comparison with \citep{shin2026hybridquant} we also quantize every KV
append and every state write of the whole run with the released hooks of that work (scope \emph{whole}); the image
and the text are quantized alike. The state is then stored at the end of stage~1, at the end of stage~2, after the
teacher-forced pass over the reference answer, and after every decoded token. With error feedback the residual is
reset at the first store of each layer (end of stage~1) and carried through the later stores. The residual buffer
is shared between the teacher-forced copy of the cache and the decoding cache, so the first decoding step continues
from the residual of the teacher-forced pass; this affects the greedy answers of the two every-write cells with
error feedback, not their losses. We report these two cells as run.

\subsection{Retained ratio}\label{sec:metric}
We report two retained ratios with the same anchors. Two anchors use the same prompt: \emph{full} (image, no
alteration) and \emph{blind} (no image: the image span and its start and end tokens are removed).

\paragraph{Accuracy retained (primary).} With $\bar s(c)$ the mean task score (defined below) of the greedy answers
to a task's $n$ samples under condition $c$,
\begin{equation}
\ret(c) = \frac{\bar s(c)-\bar s(\mathrm{blind})}{\bar s(\mathrm{full})-\bar s(\mathrm{blind})}.
\label{eq:retained-acc}
\end{equation}
$\ret=1$: the altered memory supplies the full gain in task score that the image provides; $\ret=0$: none of it;
$\ret<0$: worse than no image. It is defined when $\bar s(\mathrm{full})>\bar s(\mathrm{blind})$, which we check
per task before reporting.

\paragraph{Loss retained (secondary).} Let the reference answer have tokens $a_{1:m}$. For sample $i$ under condition $c$,
\begin{equation}
\NLL_i(c) = -\frac{1}{m}\sum_{j=1}^{m}\log p_c\big(a_j \mid x,\, a_{<j}\big),
\end{equation}
where $p_c$ reads the memory produced by condition $c$. With $\bar N(c)=\frac1n\sum_i\NLL_i(c)$ over a task's
$n$ samples,
\begin{equation}
\ret_{\NLL}(c) = \frac{\bar N(\mathrm{blind})-\bar N(c)}{\bar N(\mathrm{blind})-\bar N(\mathrm{full})},
\label{eq:retained}
\end{equation}
read as $\ret$ with the reduction in answer loss in place of the gain in score. Both ratios are ratios of dataset
means, not means of per-sample ratios, whose denominators can be near zero (for scores in $\{0,1\}$ they are
undefined for most samples). Writing $B_i,F_i,C_i$ for the three per-sample losses,
\begin{equation}
\begin{aligned}
\ret_{\NLL}(c)&=\frac{\sum_i (B_i-C_i)}{\sum_i (B_i-F_i)}=\sum_i \omega_i\,\frac{B_i-C_i}{B_i-F_i},\\
\omega_i&=\frac{B_i-F_i}{\sum_{i'}(B_{i'}-F_{i'})},
\end{aligned}
\label{eq:retained-weights}
\end{equation}
where the second equality requires $B_i\ne F_i$ for every sample. $\ret_{\NLL}$ thus weights each sample by how much the
image helps it: samples the image barely helps contribute little, and samples it hurts ($B_i<F_i$) enter with
negative weight. Every
sample's loss is a per-token mean, so long answers do not dominate. It is defined when $\bar N(\mathrm{blind})>\bar N(\mathrm{full})$, which we check
per task before reporting. For both ratios the 95\% interval is a paired percentile bootstrap
\citep{efron1993bootstrap}: 2,000 resamples of sample indices with replacement (seed 0), the same indices for the
three means; resamples with a zero denominator are dropped.

\paragraph{Reference answers and task scores.} The reference for the loss is the first answer (DocVQA), the most
frequent of the ten annotator answers (TextVQA), or the single answer (ChartQA, POPE). Greedy answers are scored
with ANLS at $\tau=0.5$ \citep{biten2019stvqa} (DocVQA), relaxed accuracy with 5\% relative tolerance
\citep{methani2020plotqa,masry2022chartqa} (ChartQA), VQA accuracy
$\frac{1}{10}\sum_{i=1}^{10}\min\!\big(1,\tfrac13\#\{j\neq i: a^{(j)}=\hat a\}\big)$ \citep{antol2015vqa} (TextVQA),
and yes/no accuracy and F1 with \emph{yes} as the positive class (POPE), all after one shared normalisation
(lower case; punctuation except decimal points and percent signs removed; articles removed).

\paragraph{Why accuracy is primary.} The loss is taken on the reference string as released, including its letter
case, whereas the scores are computed after lower-casing. The two disagree where the model's own casing differs
from the reference: in the unaltered condition, the greedy answer differs from the reference only in letter case
for 37\% of POPE samples (references are lower-case \emph{yes}/\emph{no}, the model writes \emph{Yes}/\emph{No})
and 20\% of DocVQA samples, against under 1\% for ChartQA and TextVQA. On those samples $\NLL_i$ measures the cost
of an unusual casing as well as of a wrong answer, so a condition that only shifts casing moves $\ret_{\NLL}$ and
not $\ret$; $\ret_{\NLL}$ can then exceed 1 or change sign while the answers stay correct. We therefore draw
conclusions from $\ret$, report $\ret_{\NLL}$ alongside, and mark the POPE and DocVQA columns of $\ret_{\NLL}$.

\subsection{Memory accounting}\label{sec:budget}
For the equal-memory comparison we charge a condition
\begin{equation}
\mathrm{MB}(c) = \frac{b_{kv}\,|\mathrm{KV}|(n_v'+n_t) + b_s\,|S|}{8\cdot 10^{6}},
\label{eq:mb}
\end{equation}
with $n_v'$ the visual tokens kept, $n_t$ the text tokens, $b_{kv}\in\{16,4,0\}$ (full, 4-bit, zero) and
$b_s\in\{32,8,6,0\}$; noise is charged at its matched bit-width. This is deployment accounting: all KV rows are
charged at $b_{kv}$, although the one-shot intervention leaves the text rows at 16 bits. Scales and zero points
(about $32/G=0.25$ bits per element for fp16 pairs) and the convolution cache are not counted.

\subsection{Caveats of the interventions}\label{sec:caveats}
\paragraph{Zeroed keys still take attention.} A zero key gives the logit $q^{\top}0/\sqrt{d}=0$, not $-\infty$, so
each zeroed visual position keeps a softmax weight $w_i=1/\mathcal{Z}$, with $\mathcal{Z}$ the softmax normaliser of the
query, and contributes the zero value. The attention output becomes $\sum_{i\notin\vis}w_iv_i$ with
$\sum_{i\notin\vis}w_i = 1-n_v/\mathcal{Z}<1$: KV zero removes the visual
content and also shrinks the attention output by the mass the zeroed rows absorb. Masking the visual positions
would remove the content and renormalise, which is what the drop level does; \citep{afendulev2026recalls} avoid
zero keys for this reason. The difference between KV zero and KV drop measures the dilution.

\paragraph{The convolution cache leaks the last visual tokens.} Unlike \citep{afendulev2026recalls}, who drop the
convolution cache together with the state, we leave it in place, following \citep{shin2026hybridquant}. $C^{\ell}_e$ holds the inputs of the last positions
of the span, and the causal convolution of kernel $\omega=4$ mixes them into the GDN inputs of the first $\omega-1=3$
tokens after the span. State zero therefore leaves a short local channel from the last three visual tokens into the
first question-side tokens (and, through their hidden states, into everything above them). The $0_C$ level
removes this channel, and its difference from state zero measures it.

\paragraph{What each intervention leaves.} Table~\ref{tab:channels} lists the carriers of image information left
after each intervention. The prefix rows of the KV cache precede the image and carry none of it. Zeroing both
memories leaves only the convolution channel and the attention dilution of the zeroed keys, so $\ret$ of that cell
bounds what these two side effects contribute. KV drop with state $0_C$ leaves no carrier at all; its $\ret$ should
be close to 0, and it serves as a check of the protocol (it differs from the blind anchor only in that the prompt
keeps the vision start and end tokens and the original positions).

\begin{table}[t]
\centering\small
\caption{Carriers of image information after each intervention. \checkmark\ intact, $\sim$ degraded,
-- removed. Conv: the last three visual tokens through the convolution cache.}
\label{tab:channels}
\setlength{\tabcolsep}{3.5pt}
\begin{tabular}{lccc}
\toprule
Intervention & visual KV & state & conv \\
\midrule
full & \checkmark & \checkmark & \checkmark \\
KV $Q_4$, $N_4$ & $\sim$ & \checkmark & \checkmark \\
KV 0 & -- (dilution) & \checkmark & \checkmark \\
state $Q_b$, $Q_b^{\mathrm{EF}}$, $N_8$ & \checkmark & $\sim$ & \checkmark \\
state 0 & \checkmark & -- & \checkmark \\
KV drop & -- & \checkmark & \checkmark \\
state $0_C$ & \checkmark & -- & -- \\
KV 0 + state 0 & -- (dilution) & -- & \checkmark \\
KV drop + state $0_C$ & -- & -- & -- \\
deletion, keep $\kappa$ & $\kappa n_v$ rows & $\kappa n_v$ tokens & \checkmark \\
\bottomrule
\end{tabular}
\end{table}

\paragraph{State zero also forgets the prefix.} $S^{\ell}_e$ summarises $P$ as well as $\vis$; zeroing it removes
both. The prefix is the fixed chat-template header, the same for every sample.

\subsection{Predictions}\label{sec:predictions}
We state what prior work predicts before reporting results. (P1) If exact retrieval goes through attention, as in
text \citep{afendulev2026recalls}, then reading tasks (DocVQA, TextVQA, and the values read off charts in ChartQA)
should lose most of the image's contribution under KV zero and little under state zero. (P2) A coarse judgement such
as object presence (POPE) may survive through the state alone, as the gist of a text context does
\citep{afendulev2026recalls}. (P3) In the one-shot cells a single rounding error is injected after the image and then
carried, and damped by the decay, through the unquantized updates of the question tokens; the repeated injection
that made the state fragile under every-write quantization \citep{shin2026hybridquant} does not occur, so their loss
should be well below that of the every-write cells at the same bit-widths. (P4) Error
feedback can only matter for images with $n_v>256$ ($C>1$). Section~\ref{sec:res-predictions} reports the outcome of
each.

\section{Experimental Setup}\label{sec:setup}
\paragraph{Models.} Qwen3.5-0.8B in all phases run (1, 2, 3 and 5), bf16 weights, the post-trained (non-base)
checkpoint, and Qwen3.5-4B for a check of five conditions (Section~\ref{sec:res-scale}). The planned 9B phase
(phase 4) is not run in this version. On the MPS backend neither the fla kernels
nor the fused causal convolution are available, so GDN and its convolution run in the library's PyTorch reference
implementation; transformers 5.22.2 and torch 2.15.0, as recorded in every result row. The 4B check ran with
transformers 5.22.1 and torch 2.14.1 (CUDA 13.0); its rows do not record which GDN kernel was used, but the hook
counts confirm that every cache write went through the hooked methods.

\paragraph{Data.} Fixed random subsets (seed 0) of DocVQA validation (200) \citep{mathew2021docvqa}, ChartQA test
(200) \citep{masry2022chartqa}, TextVQA validation (200) \citep{singh2019textvqa} and POPE (300) \citep{li2023pope},
from the lmms-lab copies used by lmms-eval \citep{zhang2025lmmseval} at pinned revisions; the sample ids are released.
Every question gets the same instruction, ``Answer the question using a single word or phrase.'', in the chat
template without a system prompt, rendered with \texttt{enable\_thinking=False} so that the prompt closes an empty
thinking block before the answer (non-thinking mode); the code rejects any prompt that ends in an open thinking
block, since the 4B and 9B templates open one by default.

\paragraph{Conditions.} Phase 1 (which memory): $f\in\{Q_4,\,N_4,\,0\}$ with the state unaltered;
the state levels $Q_8$, $Q_8^{\mathrm{EF}}$, $Q_6$, $Q_6^{\mathrm{EF}}$, $N_8$ and $0$ with the KV unaltered; and both zeroed. Phase 2 (bits):
the state levels alone and with $f=Q_4$, and the two every-write cells (KV4 with $Q_8$ and $Q_8^{\mathrm{EF}}$).
Phase 3 (tokens versus bits): $\kappa\in\{1,0.5,0.25\}$ uniform, with KV at 16 or 4 bits, and $\kappa=0.5$ random.
Phase 5 (clean removal): KV drop, state $0_C$, and both. (Phase 4, five conditions on 9B, is not run.) Each condition also has the two anchors per task. Batch size 1 and greedy decoding throughout.

\paragraph{Compute.} One Apple M3 Pro laptop with 18\,GB of unified memory (MPS backend) for 0.8B: the four
phases evaluated 23,400 samples in 4.7 hours of summed per-sample time, 0.54--0.81\,s per sample by phase. The 4B
check took 2,800 samples at 0.58\,s each on one NVIDIA A100-SXM4-40GB (Google Colab, about 4 compute units, peak
9.2\,GB of GPU memory; Appendix~\ref{app:compute}).

\section{Results}
\begin{figure*}[t]
\centering
\includegraphics[width=0.75\textwidth]{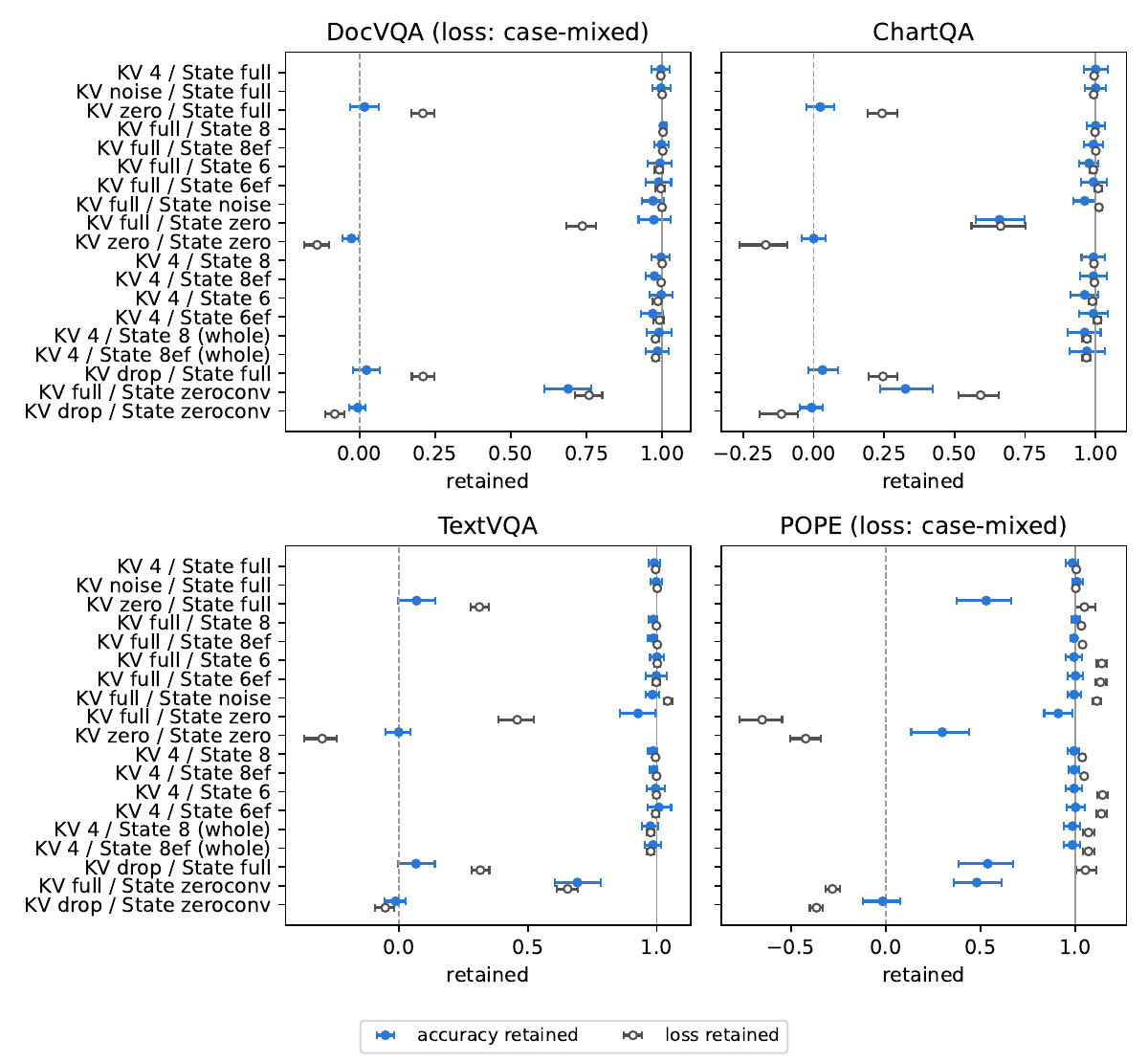}
\caption{Accuracy retained $\ret$ (filled) and loss retained $\ret_{\NLL}$ (open) with 95\% paired bootstrap
intervals, Qwen3.5-0.8B. $1$: the altered cache supplies the image's full gain; $0$ (dashed): none of it. The loss
ratio on DocVQA and POPE mixes in the letter case of the reference (Section~\ref{sec:metric}).}
\label{fig:retained}
\end{figure*}

All numbers are from Qwen3.5-0.8B on the full subsets (Section~\ref{sec:setup}), except
Section~\ref{sec:res-scale} (4B). The unaltered and blind accuracies
are 0.880/0.053 (DocVQA), 0.745/0.100 (ChartQA), 0.726/0.062 (TextVQA) and 0.867/0.463 (POPE), so $\ret$ is
defined on every task; POPE has the smallest gap (0.40). Figure~\ref{fig:retained} shows both ratios for every
condition and Table~\ref{tab:main} the accuracy ratio; the loss ratio and the raw scores are in
Appendix~\ref{app:results}.

\begin{table*}[t]
\centering\small
\caption{Accuracy retained $\ret$ [95\% CI] per condition and task, Qwen3.5-0.8B. KV and state levels as in
Section~\ref{sec:interventions}; ``ef'': error feedback; ``whole'': every-write quantization of the whole run.}
\label{tab:main}
\begin{adjustbox}{max width=\textwidth}\begin{tabular}{lcccc}
\toprule
condition & DocVQA & ChartQA & TextVQA & POPE \\
\midrule
KV 4 / State full & 1.00 {\scriptsize[0.97, 1.02]} & 1.00 {\scriptsize[0.96, 1.04]} & 0.99 {\scriptsize[0.97, 1.01]} & 0.98 {\scriptsize[0.95, 1.02]} \\
KV noise / State full & 1.00 {\scriptsize[0.97, 1.03]} & 1.00 {\scriptsize[0.96, 1.04]} & 1.00 {\scriptsize[0.98, 1.02]} & 1.01 {\scriptsize[0.98, 1.04]} \\
KV zero / State full & 0.02 {\scriptsize[-0.03, 0.06]} & 0.02 {\scriptsize[-0.02, 0.07]} & 0.07 {\scriptsize[-0.00, 0.14]} & 0.53 {\scriptsize[0.37, 0.66]} \\
KV full / State 8 & 1.00 {\scriptsize[1.00, 1.01]} & 1.00 {\scriptsize[0.97, 1.03]} & 0.99 {\scriptsize[0.97, 1.00]} & 1.00 {\scriptsize[0.98, 1.03]} \\
KV full / State 8ef & 1.00 {\scriptsize[0.97, 1.02]} & 0.99 {\scriptsize[0.96, 1.03]} & 0.99 {\scriptsize[0.97, 1.00]} & 0.99 {\scriptsize[0.97, 1.00]} \\
KV full / State 6 & 0.99 {\scriptsize[0.95, 1.03]} & 0.98 {\scriptsize[0.94, 1.01]} & 1.00 {\scriptsize[0.97, 1.03]} & 0.99 {\scriptsize[0.95, 1.03]} \\
KV full / State 6ef & 0.99 {\scriptsize[0.95, 1.03]} & 0.99 {\scriptsize[0.95, 1.04]} & 1.00 {\scriptsize[0.96, 1.04]} & 1.00 {\scriptsize[0.96, 1.04]} \\
KV full / State noise & 0.97 {\scriptsize[0.93, 1.01]} & 0.96 {\scriptsize[0.92, 1.00]} & 0.98 {\scriptsize[0.96, 1.01]} & 0.99 {\scriptsize[0.96, 1.03]} \\
KV full / State zero & 0.97 {\scriptsize[0.92, 1.03]} & 0.66 {\scriptsize[0.57, 0.75]} & 0.93 {\scriptsize[0.86, 1.00]} & 0.91 {\scriptsize[0.83, 0.98]} \\
KV zero / State zero & -0.03 {\scriptsize[-0.06, -0.00]} & 0.00 {\scriptsize[-0.04, 0.04]} & -0.00 {\scriptsize[-0.05, 0.04]} & 0.30 {\scriptsize[0.13, 0.44]} \\
KV 4 / State 8 & 1.00 {\scriptsize[0.97, 1.02]} & 0.99 {\scriptsize[0.95, 1.03]} & 0.99 {\scriptsize[0.97, 1.00]} & 0.99 {\scriptsize[0.96, 1.02]} \\
KV 4 / State 8ef & 0.97 {\scriptsize[0.95, 1.00]} & 0.99 {\scriptsize[0.95, 1.04]} & 0.99 {\scriptsize[0.97, 1.00]} & 0.99 {\scriptsize[0.96, 1.02]} \\
KV 4 / State 6 & 1.00 {\scriptsize[0.96, 1.03]} & 0.96 {\scriptsize[0.91, 1.01]} & 1.00 {\scriptsize[0.96, 1.03]} & 0.99 {\scriptsize[0.95, 1.03]} \\
KV 4 / State 6ef & 0.97 {\scriptsize[0.93, 1.00]} & 0.99 {\scriptsize[0.94, 1.04]} & 1.01 {\scriptsize[0.97, 1.06]} & 1.00 {\scriptsize[0.95, 1.05]} \\
KV 4 / State 8 (whole) & 0.99 {\scriptsize[0.95, 1.03]} & 0.96 {\scriptsize[0.90, 1.02]} & 0.98 {\scriptsize[0.94, 1.00]} & 0.98 {\scriptsize[0.94, 1.02]} \\
KV 4 / State 8ef (whole) & 0.98 {\scriptsize[0.95, 1.02]} & 0.97 {\scriptsize[0.91, 1.03]} & 0.99 {\scriptsize[0.95, 1.02]} & 0.98 {\scriptsize[0.94, 1.02]} \\
KV drop / State full & 0.02 {\scriptsize[-0.02, 0.07]} & 0.03 {\scriptsize[-0.02, 0.09]} & 0.07 {\scriptsize[-0.00, 0.14]} & 0.54 {\scriptsize[0.38, 0.67]} \\
KV full / State zeroconv & 0.69 {\scriptsize[0.61, 0.77]} & 0.33 {\scriptsize[0.24, 0.42]} & 0.69 {\scriptsize[0.60, 0.78]} & 0.48 {\scriptsize[0.36, 0.61]} \\
KV drop / State zeroconv & -0.01 {\scriptsize[-0.03, 0.02]} & -0.01 {\scriptsize[-0.05, 0.03]} & -0.01 {\scriptsize[-0.06, 0.02]} & -0.02 {\scriptsize[-0.12, 0.08]} \\
\bottomrule
\end{tabular}
\end{adjustbox}
\end{table*}

\subsection{Which memory carries the image}\label{sec:res-probe}
\paragraph{The KV rows are necessary for reading.} Zeroing the visual KV rows leaves $\ret=0.02$, $0.02$ and $0.07$
on DocVQA, ChartQA and TextVQA, all with intervals that include or touch 0: the state, written by every visual token
and larger than the visual KV rows of every image here, cannot supply the answer to a reading question on its own.
On POPE it supplies about half ($\ret=0.53$ [0.37, 0.66]). Dropping the rows instead of zeroing them gives the same
values (0.02, 0.03, 0.07, 0.54), so the softmax mass that zeroed keys absorb (Section~\ref{sec:caveats}) does not
matter here, and KV zero can be read as removal.

\begin{figure}[t]
\centering
\includegraphics[width=\columnwidth]{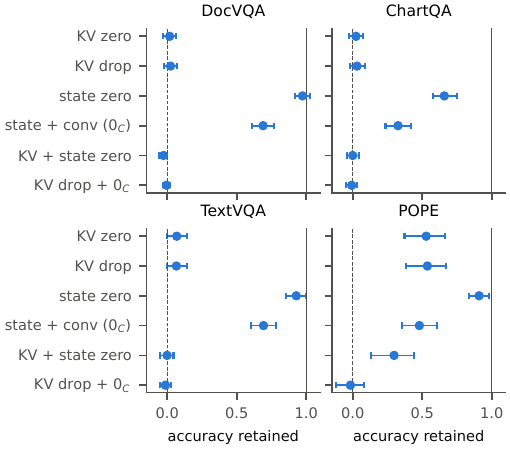}
\caption{Accuracy retained when carriers of the image are removed (95\% CI). ``Zero'' keeps the zeroed KV rows in
the softmax; ``drop'' removes them. ``State zero'' leaves the convolution cache, which still holds the last three
visual tokens; $0_C$ clears it too.}
\label{fig:channels}
\end{figure}

\paragraph{Without the state, most of the gain remains, but less once the convolution cache goes too.} Zeroing the
state leaves $\ret=0.97$, $0.66$, $0.93$ and $0.91$. That number includes the convolution channel: clearing the
convolution cache together with the state ($0_C$) lowers it to $0.69$, $0.33$, $0.69$ and $0.48$
(Figure~\ref{fig:channels}). The KV rows alone therefore carry well under the full gain; the state and the
convolution cache contribute on every task, most on ChartQA. The size of the convolution effect is out of
proportion to its width of three visual tokens. These interventions cannot tell whether those tokens carry image
content into the question or whether clearing them mainly disturbs the GDN layers at the start of the question; the
POPE cell with both memories zeroed, which keeps only this channel, retains 0.30 [0.13, 0.44], against $\le 0$ on the
reading tasks.

\paragraph{The protocol closes.} With the KV rows dropped and the state and convolution cache cleared, nothing that
the image wrote is left, and $\ret$ is $-0.01$, $-0.01$, $-0.01$ and $-0.02$, with every interval covering 0.
Everything the image contributes reaches the answer through these three carriers.

\paragraph{Matched noise.} Replacing the KV rows by noise of the 4-bit error's RMS is as harmless as 4-bit
quantization ($\ret\ge0.98$ for both). State noise at the 8-bit error's RMS keeps $0.96$--$0.99$, slightly below $Q_8$
($0.99$--$1.00$), but within overlapping intervals; at these error sizes the structure of the rounding error does
not matter.

\subsection{How many bits each memory needs after reading}\label{sec:res-bits}
Quantizing the state once after the image costs nothing measurable at 8 or 6 bits ($\ret=0.98$--$1.00$), alone or
together with 4-bit KV (0.96--1.01). With 4-bit KV and a 6-bit state the charged cache falls from 34.3 to 7.4\,MB on
DocVQA, 24.6 to 5.0 (ChartQA), 28.4 to 5.9 (TextVQA) and 22.6 to 4.5\,MB (POPE) by \eqref{eq:mb}. Error feedback
during the image prefill makes no difference at either bit-width: every $Q_b$/$Q_b^{\mathrm{EF}}$ pair is within
0.03 and inside each other's interval, although almost every image spans several 256-token chunks (DocVQA: 188 of
200 images have five; median $n_v$ is 1,240 for DocVQA, 425 for ChartQA, 768 for TextVQA and 270 for POPE).
Quantizing every write of the whole run (KV4 with $Q_8$) instead of once costs 0.02 in $\ret_{\NLL}$ on each of
DocVQA, ChartQA and TextVQA (0.97--0.98 against 0.99--1.00; the intervals at most touch), and 0.01--0.03 in $\ret$,
inside the intervals.

\subsection{Fewer visual tokens or fewer bits}\label{sec:res-tokens}
\begin{figure}[t]
\centering
\includegraphics[width=\columnwidth]{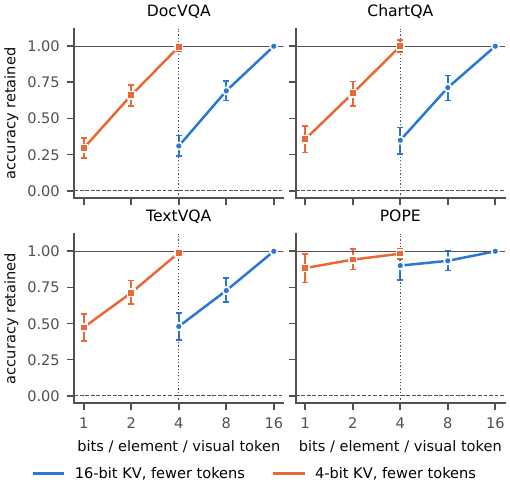}
\caption{Accuracy retained against the bits that the image's KV rows cost per element and original visual token
($\kappa\,b_{kv}$), with 95\% CI. Each line deletes visual tokens uniformly ($\kappa=1,0.5,0.25$) at a fixed KV
bit-width. Dotted: the equal-cost pair (all tokens at 4 bits; a quarter of the tokens at 16 bits).}
\label{fig:tokens}
\end{figure}

The image's KV rows cost $\kappa\,b_{kv}$ bits per element and original visual token: 16, 8, 4 at
$\kappa=1,0.5,0.25$ with 16-bit KV, and 4, 2, 1 with 4-bit KV. The equal-memory pair is therefore $\kappa=0.25$ at
16 bits against $\kappa=1$ at 4 bits (4 bits each); the state (32 bits) is the same in both, and the text rows
differ (16 versus 4 bits), which \eqref{eq:mb} charges. Figure~\ref{fig:tokens} shows the whole grid. At 4 bits per
element per visual token, quantizing keeps $\ret=1.00$, $1.00$, $0.99$ and $0.98$, while deleting three quarters of
the tokens keeps $0.31$, $0.35$ and $0.48$ on the reading tasks and $0.90$ on POPE. On the reading tasks, deletion loses 0.25--0.4 of the
gain for every halving of the tokens, at either bit-width (Appendix~\ref{app:results}, Table~\ref{tab:tokens}),
in line with the case made for visual KV quantization in transformer VLMs \citep{han2025calibquant}. Our deletion is
uniform or random before the image is read; attention-guided pruning \citep{chen2024fastv} is not compared here. Uniform and random deletion at
$\kappa=0.5$ agree within their intervals (0.69 against 0.62 on DocVQA, 0.73 against 0.78 on TextVQA). Object
presence is the exception: POPE keeps 0.88--0.90 at a quarter of the tokens, consistent with POPE keeping half of
its gain with no visual KV rows at all.

\subsection{Check at 4B}\label{sec:res-scale}
We repeated five conditions on Qwen3.5-4B on the first 100 samples of each subset, on one A100 (Colab;
Table~\ref{tab:4b}). The KV rows are again necessary for reading: KV zero leaves $\ret=0.05$, $0.06$ and $0.06$, with
intervals that include 0, as at 0.8B (0.02--0.07). POPE keeps 0.41 [0.21, 0.67] without them; its unaltered--blind
gap is only 0.29 at 4B, hence the wide interval. The state is less needed than at 0.8B: zeroing it, with the
convolution cache left in place, keeps $\ret=1.00$--$1.07$ on every task, including ChartQA, where 0.8B kept only
0.66, and the loss ratio agrees on the reading tasks (1.00--1.01). 4-bit KV, the 8-bit state and both together are
lossless ($\ret\ge0.99$). The form effect of Section~\ref{sec:res-scores} recurs: the unaltered 4B model answers
POPE in lower case throughout, and after state zero 68\% of its answers are capitalised ($\ret_{\NLL}=0.58$ at
$\ret=1.07$). With 100 samples per task these intervals are wider than at 0.8B, and the state--convolution split
(phase 5) was not run at 4B.

\begin{table*}[t]
\centering\small
\caption{Accuracy retained $\ret$ [95\% CI] on Qwen3.5-4B (first 100 samples per task; A100), with the 0.8B value
on the full subsets in parentheses. ``State zero'' leaves the convolution cache.}
\label{tab:4b}
\begin{tabular}{lcccc}
\toprule
condition & DocVQA & ChartQA & TextVQA & POPE \\
\midrule
unaltered / blind accuracy & 0.92 / 0.06 & 0.80 / 0.11 & 0.79 / 0.06 & 0.88 / 0.59 \\
\midrule
KV $Q_4$ & 1.00 {\scriptsize[1.00, 1.00]} (1.00) & 1.00 {\scriptsize[1.00, 1.00]} (1.00) & 0.99 {\scriptsize[0.97, 1.00]} (0.99) & 1.00 {\scriptsize[1.00, 1.00]} (0.98) \\
KV zero & 0.05 {\scriptsize[-0.01, 0.11]} (0.02) & 0.06 {\scriptsize[-0.04, 0.14]} (0.02) & 0.06 {\scriptsize[-0.02, 0.14]} (0.07) & 0.41 {\scriptsize[0.21, 0.67]} (0.53) \\
state $Q_8$ & 1.00 {\scriptsize[1.00, 1.00]} (1.00) & 1.00 {\scriptsize[0.96, 1.04]} (1.00) & 1.00 {\scriptsize[1.00, 1.00]} (0.99) & 1.00 {\scriptsize[1.00, 1.00]} (1.00) \\
state zero & 1.04 {\scriptsize[1.00, 1.08]} (0.97) & 1.00 {\scriptsize[0.94, 1.06]} (0.66) & 1.02 {\scriptsize[0.97, 1.08]} (0.93) & 1.07 {\scriptsize[0.95, 1.27]} (0.91) \\
KV $Q_4$ + state $Q_8^{\mathrm{EF}}$ & 1.00 {\scriptsize[1.00, 1.00]} (0.97) & 1.00 {\scriptsize[1.00, 1.00]} (0.99) & 1.01 {\scriptsize[0.99, 1.03]} (0.99) & 1.00 {\scriptsize[1.00, 1.00]} (0.99) \\
\bottomrule
\end{tabular}

\end{table*}

\subsection{Task scores and the loss ratio}\label{sec:res-scores}
On the three reading tasks accuracy and the loss of the reference order the conditions alike, but not on one
scale: $\ret_{\NLL}$ is higher than $\ret$ when the visual KV rows are removed (0.21--0.32 against 0.02--0.07) and
lower when the state is on DocVQA and TextVQA (Figure~\ref{fig:case}, Appendix~\ref{app:pope-case}). On POPE they disagree in sign:
state zero keeps $\ret=0.91$ but has $\ret_{\NLL}=-0.65$, and the 6-bit state has $\ret_{\NLL}=1.14$ at
$\ret=0.99$. The greedy answers explain it. The reference is the lower-case word \emph{yes} or \emph{no}; the
unaltered model writes it capitalised in 40\% of samples, the blind model in 100\%, and after state zero in 91\%,
after $Q_6$ in 26\%. The loss of the lower-case reference tracks this shift in form, not the correctness of the
answer. That the state controls the form of the answer parallels the text-only finding that the output language
and a persona survive through the recurrent state \citep{afendulev2026recalls}. POPE F1 falls further than accuracy
when the visual KV rows are removed (0.55 against 0.68 under KV zero) and orders the removal conditions somewhat
differently (Appendix~\ref{app:results}, Table~\ref{tab:scores}).

\subsection{The predictions}\label{sec:res-predictions}
(P1) Holds: reading tasks lose almost all of the gain without the visual KV rows (0.02--0.07) and keep most of it
without the state (0.66--0.97). (P2) Holds in part: POPE keeps half of its gain from the state alone (0.53), far more
than reading tasks, but not all of it. (P3) Holds, with a small margin at these bit-widths: every-write
quantization costs 0.02 of $\ret_{\NLL}$ more than the one-shot cell, with intervals that at most touch, and
nothing measurable in accuracy. (P4) Not supported in its premise: error feedback has nothing to correct, since one-shot
$Q_8$ and $Q_6$ are already lossless, although nearly all images span several chunks.

\section{Discussion and Limitations}
For serving hybrid VLMs, the results point one way. The state cannot stand in for visual KV rows on reading tasks,
so visual-token pruning that relies on the recurrent state to keep what was deleted \citep{jiang2026stateful} should
be expected to work for coarse judgements such as object presence and not for reading text. Quantizing the cache
after the image is read is nearly free: 4-bit KV and a 6-bit state keep the full gain at a fifth of the cache,
whereas spending the same KV budget on fewer tokens loses half or more of it. The state is the larger memory for
every image here, so its precision matters for the budget, and 6 bits after reading are enough at this scale. For
evaluation, a teacher-forced loss on a fixed reference string measures the form of the answer together with its
content; an intervention on the state, which shapes the form, can then look harmful or helpful while the answers do
not change.

\paragraph{Limitations.} (i) KV zero keeps softmax mass on the zeroed rows and state zero leaves the convolution
cache (Section~\ref{sec:caveats}); the drop and $0_C$ levels remove these side effects. (ii) Each intervention acts once, after the
image; it does not model a cache that stays quantized while the answer is generated, except for the two
every-write cells. (iii) $\ret_{\NLL}$ uses the loss of one reference answer per sample, verbatim and with its letter case, so a
reference that the model would phrase or case differently inflates both anchors (Section~\ref{sec:metric}); $\ret$
avoids this but is coarser, since each sample's score is close to binary.
(iv) Removing a pathway can show what the model is able to fall back on rather than what it normally uses
\citep{salazar2026pathways}: $\ret$ under KV zero or state zero measures the information the other memory can supply
on its own, not how much of it the intact model draws from each.
(v) Subsets of 200--300 samples per task, one model for the full study (0.8B) and a 100-sample check of five
conditions at 4B (Section~\ref{sec:res-scale}), one image resolution cap. (vi) The removal experiments do not
separate image content in the convolution cache from the disturbance of clearing it
(Section~\ref{sec:res-probe}).
(vii) Quantization is simulated; no memory or speed is saved in these runs. (viii) All 0.8B runs use the PyTorch reference
kernels on MPS; bf16 numerics may differ slightly from the fused CUDA kernels used in deployment. The full set of
conditions on 4B and 9B, whose memories are $8/3$ times larger with the same crossover, is left to future work.

\section{Conclusion}
In a hybrid VLM that reads an image into a softmax-attention KV cache and a Gated DeltaNet state at once, the KV rows
of the visual tokens are what reading questions depend on: without them the state supplies almost nothing, while
without the state most of the image's contribution survives, more so when the convolution cache passes on the last
visual tokens. Object presence is shared more evenly. After reading, both memories tolerate low precision, and
quantizing every visual token is far better than keeping fewer of them at the same cost. Interventions on the state
change the form of answers as well as their content, which a loss-based measure confuses with information loss.
At 4B the visual KV rows remain necessary for reading and the state becomes dispensable when the convolution cache
is kept, so the picture sharpens
rather than changes with scale.

\section*{Acknowledgments}
This work was carried out by a single author without institutional funding; the 0.8B experiments ran on the author's
laptop and the 4B check on self-funded Google Colab compute. The author used Claude (Anthropic) as an assistant for code development and manuscript editing; all
experiments, analyses and claims were designed, run and verified by the author.

\section*{Reproducibility and Data Availability}
Code, configurations, subset ids, raw per-sample results and the scripts that regenerate every table and figure
are at \url{https://github.com/skytinstone/twomemories}. Each phase is run by
\texttt{python scripts/run\_phase.py -{}-phase <name>}, the tables by \texttt{python analysis/make\_tables.py} and the
figures by \texttt{python analysis/figures.py}. Quantization uses the released \texttt{hybridquant} package
\citep{shin2026hybridquant} unchanged. All datasets are public.

\bibliographystyle{unsrtnat}
\bibliography{refs}

\appendix
\section{Implementation premises}\label{app:premises}
Checked against transformers 5.22.2 (Qwen3.5 modeling and cache code) before any run; file and line references
are in \texttt{docs/assumptions.md} of the repository.
\begin{center}\small
\setlength{\tabcolsep}{3pt}
\begin{tabular}{p{0.04\linewidth}p{0.42\linewidth}p{0.42\linewidth}}
\toprule
& Premise & Consequence for the method \\
\midrule
1 & Visual features are scattered into the input embedding only; no intermediate-layer injection. &
The caches after the span (KV, state, convolution cache) are the only carriers of the image. \\
2 & The image is one contiguous span of placeholder tokens of length $\prod(\text{grid})/m^2$. &
$\vis$ is known exactly; \eqref{eq:nv}. \\
3 & The recurrent state is stored in fp32 (PyTorch path). & State charged at 32 bits; \eqref{eq:crossover}. The PyTorch path is the one used in all runs. \\
4 & The cache is a \texttt{DynamicCache} with attention and linear-attention layers; the write methods hooked by
\texttt{hybridquant} exist unchanged. & No adapter; every-write cells use the hooks as released. \\
5 & Prefill computes GDN in 64-token chunks internally but writes the state once per forward call. &
Error feedback during the image needs one forward call per 256-token chunk \eqref{eq:ef}. \\
\bottomrule
\end{tabular}
\end{center}

\section{Conditions}\label{app:conditions}
The 22 conditions of phases 1--3 and the three of phase 5, run on Qwen3.5-0.8B, with the phases that run them;
the five marked P4 form the planned 9B phase, which is not run in this version.
Bits are the charges of \eqref{eq:mb}. Every task also has the blind anchor.
\begin{table*}[h]
\begin{center}\small
\begin{tabular}{lllccccc}
\toprule
Label & KV $f$ & state $g$ & tokens & scope & phases & $b_{kv}$ & $b_s$ \\
\midrule
KVfull\_Sfull & id & id & all & image & P1--P4 & 16 & 32 \\
KV4\_Sfull & $Q_4$ & id & all & image & P1, P2, P3 & 4 & 32 \\
KVnoise\_Sfull & $N_4$ & id & all & image & P1 & 4 & 32 \\
KVzero\_Sfull & 0 & id & all & image & P1, P4 & 0 & 32 \\
KVfull\_S8 & id & $Q_8$ & all & image & P1, P2 & 16 & 8 \\
KVfull\_S8ef & id & $Q_8^{\mathrm{EF}}$ & all & image & P1, P2 & 16 & 8 \\
KVfull\_S6 & id & $Q_6$ & all & image & P1, P2 & 16 & 6 \\
KVfull\_S6ef & id & $Q_6^{\mathrm{EF}}$ & all & image & P1, P2 & 16 & 6 \\
KVfull\_Snoise & id & $N_8$ & all & image & P1 & 16 & 8 \\
KVfull\_Szero & id & 0 & all & image & P1, P4 & 16 & 0 \\
KVzero\_Szero & 0 & 0 & all & image & P1 & 0 & 0 \\
KV4\_S8 & $Q_4$ & $Q_8$ & all & image & P2 & 4 & 8 \\
KV4\_S8ef & $Q_4$ & $Q_8^{\mathrm{EF}}$ & all & image & P2, P4 & 4 & 8 \\
KV4\_S6 & $Q_4$ & $Q_6$ & all & image & P2 & 4 & 6 \\
KV4\_S6ef & $Q_4$ & $Q_6^{\mathrm{EF}}$ & all & image & P2 & 4 & 6 \\
KV4\_S8\_whole & $Q_4$ & $Q_8$ & all & whole & P2 & 4 & 8 \\
KV4\_S8ef\_whole & $Q_4$ & $Q_8^{\mathrm{EF}}$ & all & whole & P2 & 4 & 8 \\
KVfull\_Sfull\_T50u & id & id & 50\% uniform & image & P3, P4 & 16 & 32 \\
KV4\_Sfull\_T50u & $Q_4$ & id & 50\% uniform & image & P3 & 4 & 32 \\
KVfull\_Sfull\_T25u & id & id & 25\% uniform & image & P3 & 16 & 32 \\
KV4\_Sfull\_T25u & $Q_4$ & id & 25\% uniform & image & P3 & 4 & 32 \\
KVfull\_Sfull\_T50r & id & id & 50\% random & image & P3 & 16 & 32 \\
KVdrop\_Sfull & drop & id & all & image & P5 & 0 & 32 \\
KVfull\_Szeroconv & id & $0_C$ & all & image & P5 & 16 & 0 \\
KVdrop\_Szeroconv & drop & $0_C$ & all & image & P5 & 0 & 0 \\
\bottomrule
\end{tabular}
\end{center}
\end{table*}

\section{Compute}\label{app:compute}
0.8B: one Apple M3 Pro laptop (18\,GB unified memory, MPS backend); 4B: one NVIDIA A100-SXM4-40GB on Google
Colab (4.0 compute units by the logged estimate). Seconds are summed per-sample wall time of the
evaluation (two-stage prefill, teacher-forced pass, greedy decoding) from \texttt{results/\{mac,colab\}/compute\_log.jsonl},
excluding model loading and data download. Cells shared between phases are run once and counted in the first phase
that runs them. The process footprint, including MPS memory, stayed near 8\,GB as read by the live monitor; it is
not recorded in the result rows.
\begin{center}\small
\begin{adjustbox}{max width=\columnwidth}
\begin{tabular}{llrrr}
\toprule
Run & Model & samples & s/sample & hours \\
\midrule
phase 1 & 0.8B & 10,800 & 0.73 & 2.20 \\
phase 2 & 0.8B & 5,400 & 0.81 & 1.21 \\
phase 3 & 0.8B & 4,500 & 0.54 & 0.67 \\
phase 5 & 0.8B & 2,700 & 0.78 & 0.59 \\
\midrule
total & 0.8B & 23,400 & 0.72 & 4.67 \\
check (4B, A100) & 4B & 2,800 & 0.58 & 0.45 \\
\bottomrule
\end{tabular}
\end{adjustbox}
\end{center}

\section{Loss and accuracy}\label{app:pope-case}
\begin{figure}[h]
\centering
\includegraphics[width=\columnwidth]{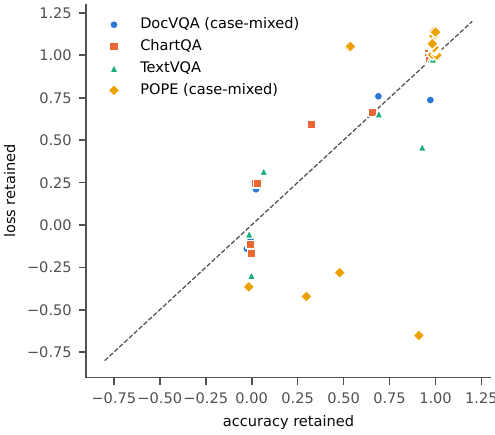}
\caption{Loss retained against accuracy retained, one point per condition and task (Qwen3.5-0.8B). Dashed: equality.}
\label{fig:case}
\end{figure}

Figure~\ref{fig:case} plots $\ret_{\NLL}$ against $\ret$ for every condition and task. Points on the diagonal agree.
ChartQA lies on it; DocVQA and TextVQA leave it under state zero, where the loss ratio is lower (0.74 and 0.46 at
$\ret=0.97$ and $0.93$); POPE leaves it in both directions. On POPE the share of greedy answers that start with a
capital letter is 0.40 unaltered, 1.00 blind, 0.91 after state zero, 0.96 after state $0_C$, 0.36 after KV zero
and 0.26 after $Q_6$, while the reference is always lower case.

\begin{table*}[h]
\centering\small
\caption{Loss retained $\ret_{\NLL}$ [95\% CI], Qwen3.5-0.8B.}
\label{tab:nll}
\begin{adjustbox}{max width=\textwidth}\begin{tabular}{lcccc}
\toprule
condition & DocVQA$^\dagger$ & ChartQA & TextVQA & POPE$^\dagger$ \\
\midrule
KV 4 / State full & 0.99 {\scriptsize[0.99, 1.00]} & 0.99 {\scriptsize[0.99, 1.00]} & 1.00 {\scriptsize[0.99, 1.00]} & 1.00 {\scriptsize[1.00, 1.01]} \\
KV noise / State full & 1.00 {\scriptsize[0.99, 1.00]} & 0.99 {\scriptsize[0.99, 1.00]} & 1.00 {\scriptsize[1.00, 1.01]} & 1.00 {\scriptsize[1.00, 1.01]} \\
KV zero / State full & 0.21 {\scriptsize[0.17, 0.25]} & 0.24 {\scriptsize[0.19, 0.30]} & 0.31 {\scriptsize[0.28, 0.35]} & 1.05 {\scriptsize[1.00, 1.10]} \\
KV full / State 8 & 1.00 {\scriptsize[1.00, 1.01]} & 1.00 {\scriptsize[0.99, 1.00]} & 1.00 {\scriptsize[0.99, 1.00]} & 1.03 {\scriptsize[1.02, 1.04]} \\
KV full / State 8ef & 1.00 {\scriptsize[1.00, 1.01]} & 1.00 {\scriptsize[1.00, 1.01]} & 1.00 {\scriptsize[1.00, 1.01]} & 1.04 {\scriptsize[1.02, 1.05]} \\
KV full / State 6 & 0.99 {\scriptsize[0.97, 1.00]} & 0.99 {\scriptsize[0.98, 1.00]} & 1.00 {\scriptsize[0.99, 1.01]} & 1.14 {\scriptsize[1.11, 1.17]} \\
KV full / State 6ef & 1.00 {\scriptsize[0.98, 1.01]} & 1.01 {\scriptsize[1.00, 1.02]} & 1.00 {\scriptsize[0.99, 1.01]} & 1.13 {\scriptsize[1.10, 1.16]} \\
KV full / State noise & 1.00 {\scriptsize[0.99, 1.01]} & 1.01 {\scriptsize[1.00, 1.02]} & 1.04 {\scriptsize[1.03, 1.06]} & 1.11 {\scriptsize[1.09, 1.14]} \\
KV full / State zero & 0.74 {\scriptsize[0.68, 0.78]} & 0.66 {\scriptsize[0.56, 0.75]} & 0.46 {\scriptsize[0.39, 0.52]} & -0.65 {\scriptsize[-0.77, -0.55]} \\
KV zero / State zero & -0.14 {\scriptsize[-0.18, -0.10]} & -0.17 {\scriptsize[-0.26, -0.10]} & -0.30 {\scriptsize[-0.37, -0.24]} & -0.42 {\scriptsize[-0.51, -0.34]} \\
KV 4 / State 8 & 1.00 {\scriptsize[0.99, 1.01]} & 0.99 {\scriptsize[0.99, 1.00]} & 1.00 {\scriptsize[0.99, 1.00]} & 1.04 {\scriptsize[1.02, 1.05]} \\
KV 4 / State 8ef & 1.00 {\scriptsize[0.99, 1.00]} & 1.00 {\scriptsize[0.99, 1.00]} & 1.00 {\scriptsize[1.00, 1.00]} & 1.05 {\scriptsize[1.03, 1.06]} \\
KV 4 / State 6 & 0.99 {\scriptsize[0.97, 1.00]} & 0.99 {\scriptsize[0.98, 1.00]} & 1.00 {\scriptsize[0.99, 1.01]} & 1.14 {\scriptsize[1.12, 1.17]} \\
KV 4 / State 6ef & 0.99 {\scriptsize[0.97, 1.00]} & 1.01 {\scriptsize[0.99, 1.02]} & 1.00 {\scriptsize[0.98, 1.01]} & 1.14 {\scriptsize[1.11, 1.17]} \\
KV 4 / State 8 (whole) & 0.98 {\scriptsize[0.97, 0.99]} & 0.97 {\scriptsize[0.95, 0.98]} & 0.98 {\scriptsize[0.96, 0.99]} & 1.07 {\scriptsize[1.04, 1.10]} \\
KV 4 / State 8ef (whole) & 0.98 {\scriptsize[0.97, 0.99]} & 0.97 {\scriptsize[0.95, 0.98]} & 0.98 {\scriptsize[0.96, 0.99]} & 1.07 {\scriptsize[1.04, 1.10]} \\
KV drop / State full & 0.21 {\scriptsize[0.17, 0.25]} & 0.25 {\scriptsize[0.20, 0.30]} & 0.32 {\scriptsize[0.28, 0.35]} & 1.05 {\scriptsize[1.00, 1.11]} \\
KV full / State zeroconv & 0.76 {\scriptsize[0.71, 0.80]} & 0.59 {\scriptsize[0.51, 0.66]} & 0.65 {\scriptsize[0.61, 0.69]} & -0.28 {\scriptsize[-0.32, -0.24]} \\
KV drop / State zeroconv & -0.08 {\scriptsize[-0.11, -0.05]} & -0.11 {\scriptsize[-0.19, -0.06]} & -0.05 {\scriptsize[-0.09, -0.02]} & -0.37 {\scriptsize[-0.40, -0.33]} \\
\bottomrule
\end{tabular}
\end{adjustbox}
\end{table*}

\section{Full results}\label{app:results}
Generated by \texttt{analysis/make\_tables.py} from \texttt{results/mac}. $^\dagger$: the loss ratio mixes in the letter
case of the reference (Section~\ref{sec:metric}).

\begin{table*}[h]
\centering\small
\caption{Task scores: ANLS (DocVQA), relaxed accuracy (ChartQA), VQA accuracy (TextVQA), accuracy / F1 (POPE).}
\label{tab:scores}
\begin{adjustbox}{max width=\textwidth}\begin{tabular}{lcccc}
\toprule
condition & DocVQA & ChartQA & TextVQA & POPE \\
\midrule
unaltered & 0.880 & 0.745 & 0.726 & 0.867 / 0.856 \\
blind (no image) & 0.053 & 0.100 & 0.062 & 0.463 / 0.462 \\
KV 4 / State full & 0.877 & 0.745 & 0.720 & 0.860 / 0.850 \\
KV noise / State full & 0.877 & 0.745 & 0.725 & 0.870 / 0.860 \\
KV zero / State full & 0.066 & 0.115 & 0.107 & 0.677 / 0.553 \\
KV full / State 8 & 0.883 & 0.745 & 0.718 & 0.867 / 0.856 \\
KV full / State 8ef & 0.878 & 0.740 & 0.718 & 0.863 / 0.852 \\
KV full / State 6 & 0.874 & 0.730 & 0.727 & 0.863 / 0.854 \\
KV full / State 6ef & 0.870 & 0.740 & 0.725 & 0.867 / 0.857 \\
KV full / State noise & 0.855 & 0.720 & 0.715 & 0.863 / 0.851 \\
KV full / State zero & 0.857 & 0.525 & 0.678 & 0.830 / 0.805 \\
KV zero / State zero & 0.031 & 0.100 & 0.061 & 0.583 / 0.309 \\
KV 4 / State 8 & 0.877 & 0.740 & 0.717 & 0.863 / 0.854 \\
KV 4 / State 8ef & 0.859 & 0.740 & 0.718 & 0.863 / 0.853 \\
KV 4 / State 6 & 0.877 & 0.720 & 0.723 & 0.863 / 0.854 \\
KV 4 / State 6ef & 0.854 & 0.740 & 0.732 & 0.867 / 0.857 \\
KV 4 / State 8 (whole) & 0.872 & 0.720 & 0.710 & 0.860 / 0.846 \\
KV 4 / State 8ef (whole) & 0.868 & 0.725 & 0.717 & 0.860 / 0.846 \\
KV drop / State full & 0.072 & 0.120 & 0.106 & 0.680 / 0.560 \\
KV full / State zeroconv & 0.623 & 0.310 & 0.521 & 0.657 / 0.713 \\
KV drop / State zeroconv & 0.048 & 0.095 & 0.053 & 0.457 / 0.407 \\
\bottomrule
\end{tabular}
\end{adjustbox}
\end{table*}

\begin{table*}[h]
\centering\small
\caption{Visual tokens kept (uniform) $\times$ KV bits: charged MB \eqref{eq:mb} and both retained ratios. MB group:
totals within 10\%; the 18.9\,MB state dominates every total.}
\label{tab:tokens}
\begin{adjustbox}{max width=\textwidth}\begin{tabular}{llcccc c}
\toprule
task & tokens & KV bits & total MB & acc retained [95\% CI] & loss retained [95\% CI] & MB group \\
\midrule
DocVQA$^\dagger$ & 100\% & full & 34.25 & 1.00 {\scriptsize[1.00, 1.00]} & 1.00 {\scriptsize[1.00, 1.00]} & A \\
DocVQA$^\dagger$ & 100\% & 4 & 22.72 & 1.00 {\scriptsize[0.97, 1.02]} & 0.99 {\scriptsize[0.99, 1.00]} & B \\
DocVQA$^\dagger$ & 50\% & full & 26.78 & 0.69 {\scriptsize[0.62, 0.76]} & 0.80 {\scriptsize[0.76, 0.83]} & C \\
DocVQA$^\dagger$ & 50\% & 4 & 20.85 & 0.66 {\scriptsize[0.59, 0.73]} & 0.79 {\scriptsize[0.75, 0.83]} & B \\
DocVQA$^\dagger$ & 25\% & full & 23.05 & 0.31 {\scriptsize[0.24, 0.38]} & 0.44 {\scriptsize[0.38, 0.51]} & B \\
DocVQA$^\dagger$ & 25\% & 4 & 19.92 & 0.29 {\scriptsize[0.23, 0.37]} & 0.43 {\scriptsize[0.37, 0.50]} & D \\
\midrule
ChartQA & 100\% & full & 24.64 & 1.00 {\scriptsize[1.00, 1.00]} & 1.00 {\scriptsize[1.00, 1.00]} & A \\
ChartQA & 100\% & 4 & 20.32 & 1.00 {\scriptsize[0.96, 1.04]} & 0.99 {\scriptsize[0.99, 1.00]} & B \\
ChartQA & 50\% & full & 22.00 & 0.71 {\scriptsize[0.62, 0.80]} & 0.74 {\scriptsize[0.69, 0.79]} & B \\
ChartQA & 50\% & 4 & 19.66 & 0.67 {\scriptsize[0.59, 0.76]} & 0.73 {\scriptsize[0.67, 0.78]} & B \\
ChartQA & 25\% & full & 20.69 & 0.35 {\scriptsize[0.25, 0.44]} & 0.41 {\scriptsize[0.30, 0.49]} & B \\
ChartQA & 25\% & 4 & 19.33 & 0.36 {\scriptsize[0.26, 0.45]} & 0.41 {\scriptsize[0.30, 0.49]} & B \\
\midrule
TextVQA & 100\% & full & 28.43 & 1.00 {\scriptsize[1.00, 1.00]} & 1.00 {\scriptsize[1.00, 1.00]} & A \\
TextVQA & 100\% & 4 & 21.26 & 0.99 {\scriptsize[0.97, 1.01]} & 1.00 {\scriptsize[0.99, 1.00]} & B \\
TextVQA & 50\% & full & 23.85 & 0.73 {\scriptsize[0.65, 0.82]} & 0.75 {\scriptsize[0.71, 0.79]} & C \\
TextVQA & 50\% & 4 & 20.12 & 0.71 {\scriptsize[0.63, 0.80]} & 0.75 {\scriptsize[0.70, 0.78]} & B \\
TextVQA & 25\% & full & 21.57 & 0.48 {\scriptsize[0.38, 0.57]} & 0.51 {\scriptsize[0.44, 0.57]} & B \\
TextVQA & 25\% & 4 & 19.55 & 0.47 {\scriptsize[0.38, 0.57]} & 0.50 {\scriptsize[0.43, 0.56]} & B \\
\midrule
POPE$^\dagger$ & 100\% & full & 22.58 & 1.00 {\scriptsize[1.00, 1.00]} & 1.00 {\scriptsize[1.00, 1.00]} & A \\
POPE$^\dagger$ & 100\% & 4 & 19.80 & 0.98 {\scriptsize[0.95, 1.02]} & 1.00 {\scriptsize[1.00, 1.01]} & B \\
POPE$^\dagger$ & 50\% & full & 20.93 & 0.93 {\scriptsize[0.87, 1.00]} & 0.34 {\scriptsize[0.28, 0.40]} & A \\
POPE$^\dagger$ & 50\% & 4 & 19.39 & 0.94 {\scriptsize[0.88, 1.02]} & 0.34 {\scriptsize[0.28, 0.40]} & B \\
POPE$^\dagger$ & 25\% & full & 20.11 & 0.90 {\scriptsize[0.80, 1.00]} & 0.24 {\scriptsize[0.18, 0.31]} & B \\
POPE$^\dagger$ & 25\% & 4 & 19.18 & 0.88 {\scriptsize[0.78, 0.98]} & 0.24 {\scriptsize[0.18, 0.31]} & B \\
\bottomrule
\end{tabular}
\end{adjustbox}
\end{table*}

\end{document}